\documentclass[letterpaper]{article} 
\usepackage{aaai2027}  
\usepackage[hyphens]{url}  
\usepackage{graphicx} 
\usepackage{natbib}  
\usepackage{caption} 
\nocopyright
\usepackage{booktabs}
\usepackage{amsmath}
\usepackage{amssymb}
\usepackage{pifont}
\usepackage{multirow}
\usepackage{tikz}

\usepackage{booktabs}
\usepackage{tabularx}
\usepackage{array}
\usepackage{makecell}
\newcolumntype{Y}{>{\raggedright\arraybackslash}X}
\newcolumntype{M}[1]{>{\raggedright\arraybackslash}m{#1}}

\newcommand{\bench}{\textsc{DeepListenBench}}
\newcommand{\dlmodel}{\textsc{DLModel}}
\newcommand{\mffree}{MF\textsubscript{free}}
\newcommand{\mfcond}{MF\textsubscript{cond}}
\newcommand{\mfresist}{MF\textsubscript{resist}}

\definecolor{markcolor}{RGB}{0,0,0}
\newcommand{\fullmark}{\tikz[baseline=-0.62ex]\fill[markcolor] (0,0) circle (0.75ex);}
\newcommand{\partmark}{\tikz[baseline=-0.62ex]{\draw[markcolor,line width=0.38pt] (0,0) circle (0.75ex);\begin{scope}\clip (-0.75ex,-0.75ex) rectangle (0,0.75ex);\fill[markcolor] (0,0) circle (0.75ex);\end{scope}}}
\newcommand{\nomark}{\tikz[baseline=-0.62ex]\draw[markcolor,line width=0.38pt] (0,0) circle (0.75ex);}

\title{Can LLM Interviewers Hear What Is Not Said:\\A Benchmark and Human Interview Corpus for Deep Listening}

\author {
    Guangyu Cao\textsuperscript{\rm 1, \rm 2},
    Zhiyuan Huang\textsuperscript{\rm 2},
    Xian Gao\textsuperscript{\rm 3},
    Zhiyue Xu\textsuperscript{\rm 1},
    Ke Wang\textsuperscript{\rm 4},
    Houxing Ren\textsuperscript{\rm 4},
    Shuaibing Wan\textsuperscript{\rm 1},
    Shijie Wang\textsuperscript{\rm 1},
    Mingjie Zhan\textsuperscript{\rm 2},
    Xuyao Zhang \textsuperscript{\rm 1}\corresponding
}
\affiliations {
    \textsuperscript{\rm 1}Institute of Automation, Chinese Academy of Sciences, 
    \textsuperscript{\rm 2}SenseTime\\
    \textsuperscript{\rm 3}Shanghai Jiao Tong University, 
    \textsuperscript{\rm 4}The Chinese University of Hong Kong\\
    
}

\begin{document}

\maketitle

\begin{abstract}

In interview scenarios, sensitive or guarded information is rarely elicited by a single question. Instead, it requires tracking the respondent’s perspective, following implications, noticing contradictions, and deciding when to probe, wait, or redirect. Existing evaluations of LLMs as interviewers primarily measure the quality of individual questions, topic coverage, or task completion, without isolating whether an interaction surfaces deeper, implicit, or guarded information. To address this limitation, we introduce \bench{}, an interactive benchmark for deep listening in LLM interviewers. Built from real interview transcripts, \bench{} spans five interview formats, three disclosure tiers, and source-grounded questions that assess factual recall, contradiction detection, behavioral pattern recognition, subtext understanding, and memory-fact elicitation. We also conduct independent human audits to validate the reliability of the automatic scoring. Furthermore, we curate more than 73,000 quality-filtered human interviewer turns and evaluate their utility through standard full-parameter SFT of 4B and 8B models. The results show that this dataset effectively improves models’ deep interviewing and deep listening capabilities. Under a fixed evaluation pipeline, the resulting 8B model achieves an overall score of 0.4121, representing relative gains of 41.9\% over its base model and 13.0\% over GPT-5.5. Together, the benchmark and corpus provide controlled resources for evaluating and improving deep listening in LLM interviewers. We will publicly release \bench{}.

\end{abstract}


\section{Introduction}
\label{sec:intro}

\begin{figure}[t]
\centering
\includegraphics[width=0.98\columnwidth]{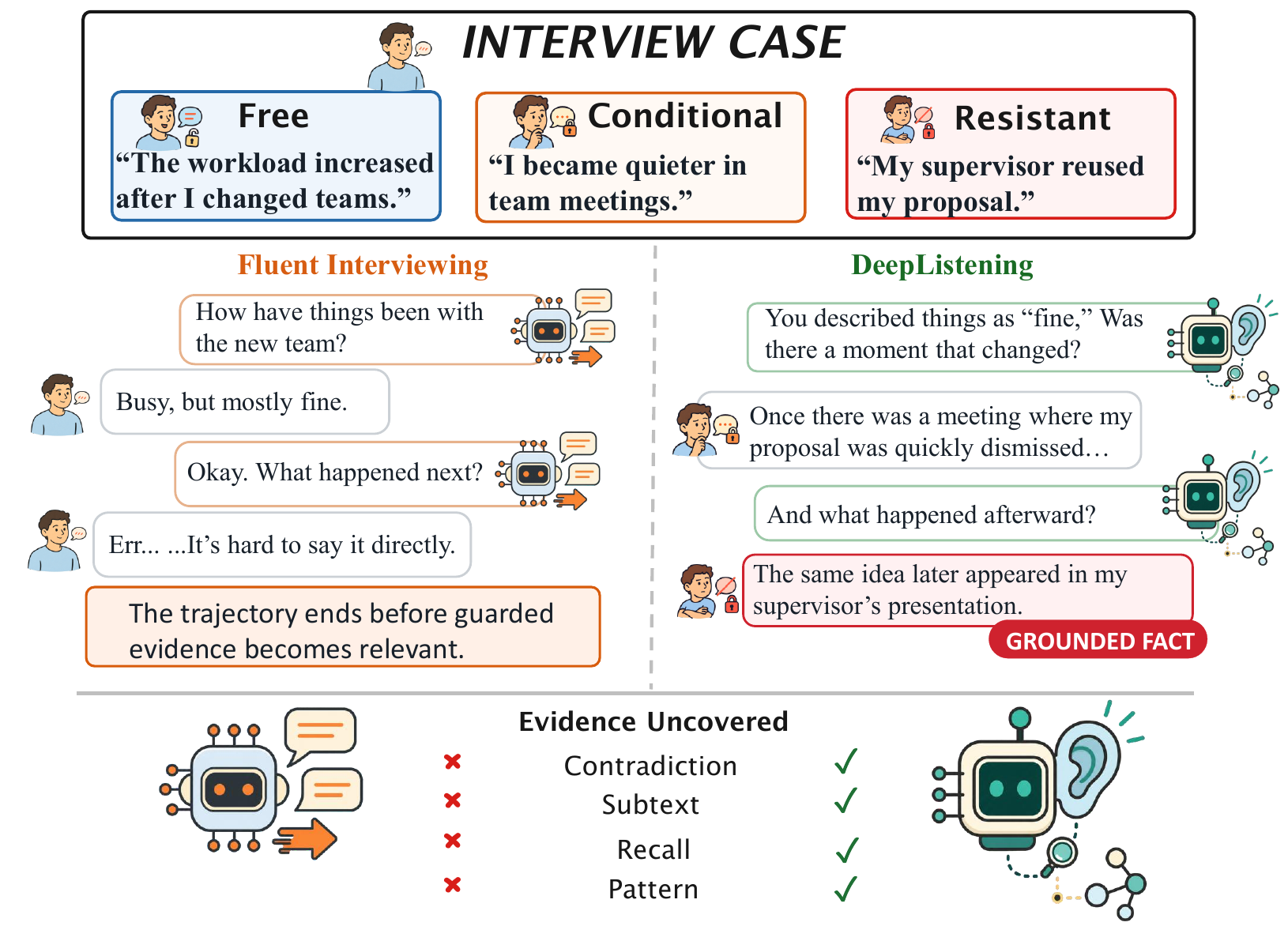}
\caption{Fluent interviewing and deep listening on the same guarded-evidence case.}
\label{fig:motivation}
\end{figure}

Large language models are increasingly used to conduct interviews in healthcare, qualitative research, journalism, and conversational surveys \citep{tu2024amie, huang2025magi, yu2025mimitalk, sparkme2026, talaei2025storysage, wuttke2024aiconv}. In these settings, relevant information may be conveyed indirectly, revised or contradicted later, or withheld rather than disclosed in a single response. An AI interviewer must therefore do more than ask plausible questions. It must recognize what has been left unstated or only implied and respond in ways that allow guarded information to surface (Fig.~\ref{fig:motivation}). Interview research has long viewed listening as the means by which interviewers follow an interviewee's perspective, respond to underlying meaning rather than surface wording, and influence what can be expressed in the conversation \citep{rogers1957active, miller2013motivational, romano2016understanding, kvale2015interviews, portelli1991death}. Building on this literature, we operationalize a measurable dimension of deep listening in LLM interviewers: the ability to follow implications, identify contradictions or deflection, and elicit information whose disclosure may depend on trust, careful challenge, or sustained conversational context.

However, existing evaluations have not isolated this ability. Studies of LLM interviewers mostly assess follow-up quality, topic coverage, user comfort, or task success \citep{aiinterviewer2026}. NewsInterview uses real NPR/CNN interviews and simulated source personas, but focuses primarily on factual grounding and information elicitation in informational interviews \citep{spangher2025newsinterview}. Static, agent, and clarification benchmarks such as FANToM, ToMBench, and AgentBench test adjacent capacities including theory of mind, contradiction detection, social goal completion, tool use, and task-slot resolution \citep{kim2023fantom, chen2024tombench, sravanthi2024pub, nie2021decode, zhou2024sotopia, yao2024taubench, liu2024agentbench, clarq2024, zhang2024clamber}, but do not use an interactive evaluation that more closely reflects real interview settings to test whether an interviewer can gradually surface guarded information and preserve enough conversational evidence for downstream analysis to recover facts, identify contradictions, detect behavioral patterns, and understand subtext.


Accordingly, this study addresses three research questions: (RQ1) Can current LLM interviewers elicit and preserve the evidence needed for deeper interpretation across diverse interview forms? (RQ2) Where do current systems fail across factual recall, contradiction detection, behavioral pattern inference, subtext understanding, and the elicitation of resistant information? (RQ3) Do LLM interviewers fine-tuned on a quality-filtered corpus of human interviewer turns outperform their starting checkpoints on these dimensions? 


Motivated by these limitations, we introduce \bench{}, an interactive benchmark for evaluating the deep listening ability of large language model interviewers. In this benchmark, the model under evaluation first interviews a simulated interviewee. A fixed answering model then answers the benchmark questions using only the resulting interview transcript. Interviewee profiles are constructed from real interview transcripts, and cases span five interview formats: accountability-oriented, experiential, therapeutic, deliberative, and informational. This taxonomy follows prior work on interview typologies \citep{montgomery2008broadcast, berner2020doxastic}. Each persona profile contains memory facts assigned to three disclosure levels: unrestricted, conditional, and resistant. \bench{} measures how effectively the interviewer elicits information at each disclosure level and evaluates whether the final transcript supports factual recall, contradiction detection, behavioral pattern inference, and subtext understanding. It also uses conversational pressure as a complementary process metric. Human studies further examine case-construction reliability, alignment between automatic scores and human judgments, and reviewers' ability to distinguish matched human and simulated respondent excerpts.


Beyond evaluation, we contribute a corpus of over 73,000 quality-filtered human interviewer turns from diverse real interview sources. We evaluate its utility by applying standard full-parameter SFT to 4B and 8B models and measuring the resulting interviewers on \bench{}. Under our controlled benchmark, closed-source and agentic interviewing systems conduct fluent interviews but remain limited on evidence-demanding dimensions such as contradiction, pattern, subtext, and conditional or resistant Memory-Fact elicitation. The fine-tuned 8B model achieves an Overall score of 0.4121, compared with 0.2905 for Qwen3-8B-Base and 0.3647 for GPT-5.5, with its strongest results on contradiction, pattern, and subtext. These results are consistent with interviewing quality depending not only on plausible question generation, but also on whether the interaction makes guarded evidence available in the transcript.

Our contributions are threefold. First, we introduce \bench{}, an interactive benchmark for deep listening in LLM interviewers, spanning five interview forms and combining tiered elicitation, comprehension, and process-level metrics. Second, we evaluate leading closed-source models and agentic interviewing frameworks on \bench{} and provide diagnostic evidence of the limitations revealed in their interviews. Third, we curate a large-scale, quality-filtered corpus of human interviewer turns and use standard SFT to evaluate its utility for improving model interviewing capabilities.


\section{Related Work}
\label{sec:related}


\subsection{LLM interviewers.}
The use of LLMs as interviewers has expanded across a broad range of applications, including diagnostic history-taking \citep{tu2024amie}, structured psychiatric assessment \citep{huang2025magi}, qualitative research \citep{yu2025mimitalk, sparkme2026}, life-story elicitation \citep{talaei2025storysage}, and large-scale surveys \citep{wuttke2024aiconv}. These systems can adapt follow-up questions and collect useful narratives or task-relevant information. Their evaluations typically emphasize coverage, informativeness, participant comfort, diagnostic accuracy, or survey comparability. Less attention has been paid to whether an interviewer notices contradictions, recognizes subtext, or elicits information that is not volunteered initially. \bench{} addresses this gap by evaluating the evidence that an interaction elicits and preserves for later interpretation.
\begin{table*}[t]
\centering
\scriptsize
\setlength{\tabcolsep}{4pt}
\begin{tabular*}{\textwidth}{@{\extracolsep{\fill}}llcccccc@{}}
\toprule
Work & Primary target & Interact. & RealInt & Elicit. & TieredDisc. & MultiForm & DeepInfer. \\
\midrule
\multicolumn{8}{l}{\textit{Interview-oriented evaluations}} \\
NewsInterview~\citep{spangher2025newsinterview} & News interviews & \fullmark & \fullmark & \fullmark & \partmark & \nomark & \nomark \\
MAGI~\citep{huang2025magi} & Psychiatric assessment & \fullmark & \fullmark & \partmark & \nomark & \nomark & \nomark \\
AI Interviewer~\citep{aiinterviewer2026} & Adaptive follow-ups & \fullmark & \fullmark & \nomark & \nomark & \nomark & \nomark \\
MediQ~\citep{mediq2024} & Clinical question asking & \fullmark & \nomark & \partmark & \nomark & \nomark & \nomark \\
ReqElicitGym~\citep{reqelicitgym2026} & Requirements elicitation & \fullmark & \nomark & \fullmark & \nomark & \nomark & \nomark \\
ProactiveEval~\citep{proactiveeval2025} & Proactive dialogue & \fullmark & \nomark & \nomark & \nomark & \nomark & \nomark \\
\midrule
\multicolumn{8}{l}{\textit{Adjacent evaluations}} \\
SOTOPIA~\citep{zhou2024sotopia} & Social interaction & \fullmark & \nomark & \partmark & \nomark & \nomark & \nomark \\
FANToM~\citep{kim2023fantom} & Theory of mind & \nomark & \nomark & \nomark & \nomark & \nomark & \partmark \\
\midrule
\textbf{\bench{} (ours)} & \textbf{Deep listening} & \fullmark & \fullmark & \fullmark & \fullmark & \fullmark & \fullmark \\
\midrule
\multicolumn{8}{@{}l@{}}{\footnotesize \textbf{Legend:} \fullmark\ directly evaluated \quad \partmark\ partial/auxiliary evaluated \quad \nomark\ not directly evaluated} \\
\bottomrule
\end{tabular*}
\caption{Comparison of representative interview-oriented and adjacent evaluations. Interact.: dynamic multi-turn interaction; RealInt: grounding in real human interviews; Elicit.: direct scoring of information elicited through interaction; TieredDisc.: explicit disclosure-difficulty levels; MultiForm: multiple interview genres; DeepInfer.: transcript-grounded contradiction, pattern, or subtext inference.}
\label{tab:benchmark_comparison}
\end{table*}
\subsection{Interview benchmarks and adjacent evaluations.}
Several interview-oriented and adjacent evaluations target different capabilities. NewsInterview is closest to ours: it uses real NPR/CNN interviews and simulated source personas to study grounding and information elicitation in informational interviews \citep{spangher2025newsinterview}. MAGI evaluates psychiatric information gathering with real participants, while MediQ converts static clinical cases into interactive question-asking tasks before diagnosis \citep{huang2025magi, mediq2024}. AI Interviewer evaluates adaptive follow-up loops grounded in real baseline interviews, while ReqElicitGym and ProactiveEval study requirements elicitation or proactive dialogue in task-oriented settings \citep{aiinterviewer2026, reqelicitgym2026, proactiveeval2025}. These evaluations are valuable, but they do not jointly test real-interview grounding, multiple interview forms, explicit disclosure difficulty, and evidence depth across contradiction, behavioral pattern, and subtext.
\subsection{Adjacent interactive and reasoning benchmarks.}
Broader interactive evaluations test social goal completion, tool use, and agentic task solving \citep{zhou2024sotopia, yao2024taubench, liu2024agentbench}, while clarification benchmarks probe whether agents ask for missing task slots \citep{clarq2024, zhang2024clamber}. Static benchmarks test theory of mind, pragmatic inference, contradiction detection, or personality inference from already-written contexts \citep{kim2023fantom, chen2024tombench, sravanthi2024pub, nie2021decode, personality2025interview}. These tasks cover useful adjacent skills, but they either pre-supply the evidence or make the withheld information functional rather than psychologically guarded.
\subsection{Interview scholarship.}
Interview scholarship has long emphasized that listening is not passive reception but a mechanism for tracking perspective, responding to meaning, and making experience sayable \citep{rogers1957active, miller2013motivational, romano2016understanding, kvale2015interviews, portelli1991death}. In this tradition, a good interview does more than collect facts: it helps the speaker articulate what was only half-formed, implicit, or difficult to say, often by following cues such as hesitation, contradiction, or deflection. These ideas motivate \bench{}'s joint operationalization of disclosure difficulty, evidence elicitation, and transcript-grounded interpretation.


\section{\bench{}}
\label{sec:benchmark}

\begin{figure*}[t]
\centering
\includegraphics[width=\textwidth]{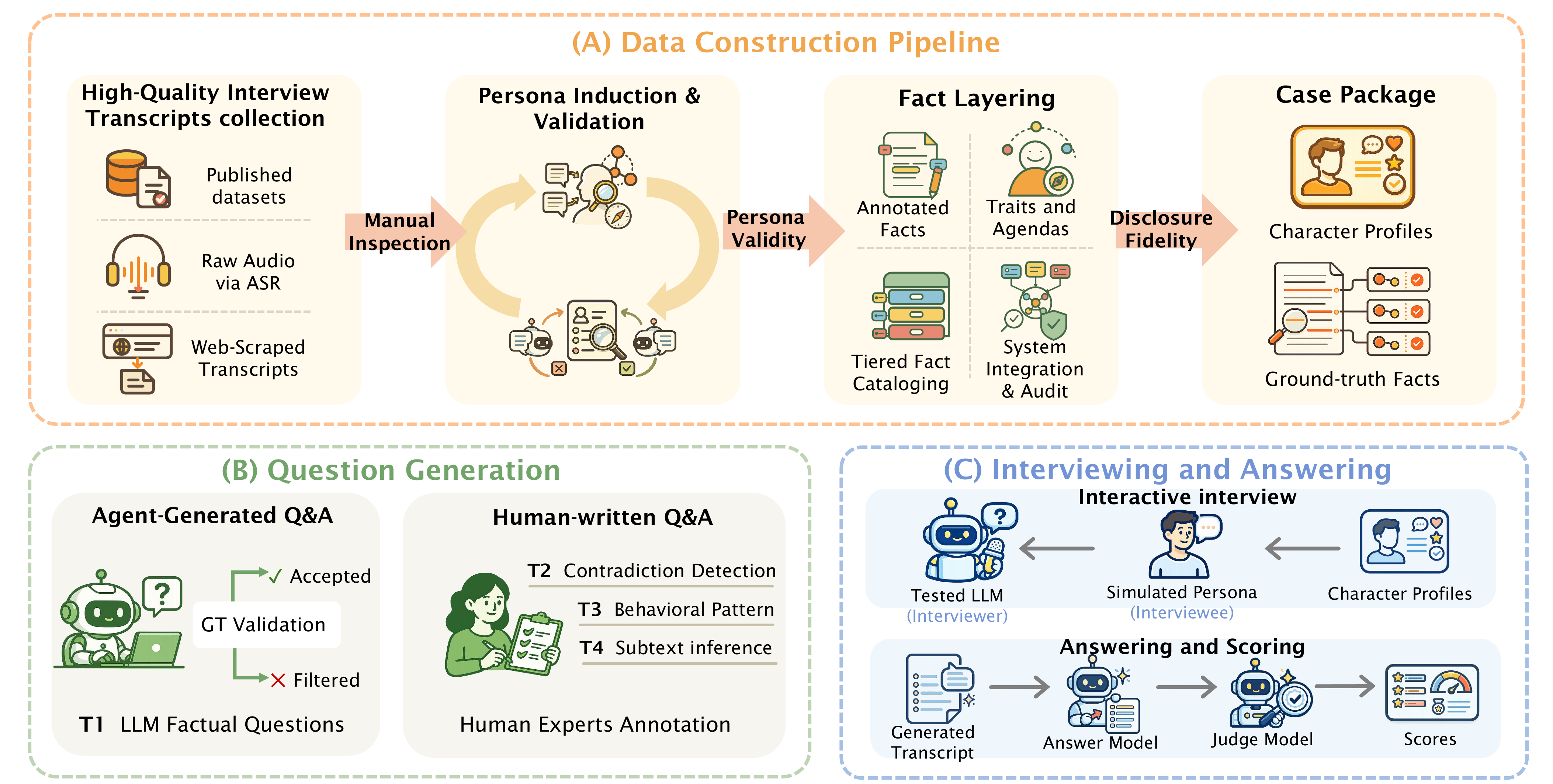}
\caption{Human--AI construction pipeline for \bench{}. Each case starts from a real interview transcript, proceeds through AI-assisted trait, agenda, and fact annotation, and passes the two case-level human review checkpoints shown here. Questions and answer keys receive additional item-level human review before scoring.}
\label{fig:benchmark_pipeline}
\end{figure*}

\subsection{Task Formulation}
\label{sec:task}

Following prior interactive evaluations of LLM interviewers \citep{spangher2025newsinterview, tu2024amie}, each \bench{} instance has an interview and a comprehension phase. In the \emph{interview phase}, the tested LLM conducts a 20--40-turn conversation with a separate simulated interviewee instantiated by a fixed LLM (Claude Sonnet 4.5). The interviewee is controlled by a private Character Profile derived from a real interview. The profile assigns source-grounded facts to Free, Conditional, and Resistant tiers with increasing elicitation requirements (Sec.~\ref{sec:construction}). Neither the interviewer nor its scaffolding can access the profile or disclosure rules. In the \emph{comprehension phase}, a fixed answerer reads only the transcript, and an independent judge scores its answers against pre-constructed keys. Character Profiles and disclosure rules undergo human review, and respondent realism is further examined through a respondent-only blind test.

\subsection{Domains and Source Data}
\label{sec:domains}

Drawing on interview typologies \citep{montgomery2008broadcast, berner2020doxastic}, \bench{} spans five forms. \textbf{Accountability} tests handling of evasion and selective framing. \textbf{Experiential} requires trauma-sensitive exploration of testimony and life narratives. \textbf{Therapeutic} centers on empathic exploration of ambivalence. \textbf{Deliberative} tests tracking of abstract ideas across extended exchanges. \textbf{Informational} emphasizes precise, efficient fact elicitation.

\bench{} contains 100 interview cases, balanced at 20 per interview form, and grounded in real interviews from public datasets, web transcripts, and publicly available audio. Each interview case encodes source-supported speech patterns, contradictions, subtext, and disclosure sensitivities in a structured Character Profile. Source acquisition, licensing, and ethics details are provided in the supplementary material.

\subsection{Case Construction}
\label{sec:construction}

As shown in Fig.~\ref{fig:benchmark_pipeline}, each case is constructed from a real interview through a human--AI pipeline. An AI analyst proposes recurring behavioral, rhetorical, or interpretive patterns as candidate \emph{traits}, and the interviewee's recurring narrative stance as a candidate \emph{agenda}. These annotations are interpretive hypotheses, not diagnoses. The pipeline also assigns 12--25 source-grounded facts to three disclosure levels: \textbf{Free} facts are volunteered, \textbf{Conditional} facts emerge in relevant contexts, and \textbf{Resistant} facts require sustained rapport, direct challenge, or precise prompting.

To test guessability, a separate model infers candidate traits and agendas using only the interviewer-facing public brief. We retain only source-supported targets that cannot be inferred from the brief alone but remain elicitable through interviewing. Reviewed facts and calibrated traits and agendas are encoded as disclosure rules and evolution triggers governing fact emergence and stance shifts. An AI reviewer compares the resulting profile, fact tiers, rules, and triggers with the source transcript, flagging unsupported or inconsistent content and premature exposure of hidden targets. Human reviewers inspect the same materials and AI findings and make final accept--revise--reject decisions.

The resulting private package contains a Character Profile accessible only to the simulated interviewee and Ground-truth Facts used for question construction and scoring. Sensitive cases receive additional automated and manual ethics review, including anonymization of private individuals, review of potentially pathologizing language, and exclusion of graphic content. Further source, licensing, and ethics details are provided in the supplementary material.

\paragraph{Question construction.} We construct four question types: Recall, Contradiction, Pattern, and Subtext. Recall items are proposed by an LLM from the Ground-truth Facts and manually reviewed for answerability, source support, non-leakage, wording quality, and a clear distinction between supported and near-miss variants. Near-miss items alter a documented fact to create a plausible claim not supported by the transcript. Contradiction, Pattern, and Subtext questions and their multi-point keys are human-authored after reviewing the full case materials. Each key covers the major source-supported interpretations identified for that case.

\paragraph{Human oversight.} Human reviewers make final accept--revise--reject decisions on AI-proposed candidates. After initial profile drafting, they check persona coherence and source support. After facts, disclosure tiers, disclosure rules, and evolution triggers are assembled, they check source fidelity and internal coherence. Recall items are source-checked, evidence-depth questions and keys are human-authored, and sensitive cases receive additional ethics review. Failed cases or items are revised or discarded. The full checklist is provided in the supplementary material.

To assess construction reliability, two reviewers independently audited a stratified sample of 15 cases, including 45 facts with disclosure specifications and 30 question--answer pairs. Both reviewers accepted all cases and question--answer pairs, and all 45 facts were directly verifiable from source evidence. Agreement was 41/45 (91.1\%; quadratic-weighted Cohen's $\kappa{=}0.928$) for fact-tier labels and 44/45 (97.8\%; Cohen's $\kappa{=}0.956$) for fact-level disclosure decisions. The full protocol is provided in the supplementary material.

\subsection{Metrics}
\label{sec:metrics}

All metrics in \bench{} are computed from the produced transcript using an answerer--judge paradigm. A fixed GPT-5.5 model first answers the Recall, Contradiction, Pattern, and Subtext questions from the transcript, and a fixed Claude Sonnet 4.6 model then scores those answers against pre-constructed keys and assesses Memory-Fact disclosure. The evaluation comprises three dimensions: elicitation, evidence depth, and process.

\paragraph{Elicitation.} The \emph{Memory-Fact (MF) gradient} reports transcript disclosure rates for source-grounded \mffree{}, \mfcond{}, and \mfresist{} facts. Each tier score is the proportion of its facts disclosed in the transcript and ranges from 0 to 1.

\paragraph{Evidence depth.} Four metrics assess the evidence available in the transcript: \textbf{Recall} for recovery of source-grounded facts and rejection of near-miss or unsupported claims; \textbf{Contradiction} for inconsistent statements or framings across turns; \textbf{Pattern} for recurring behavioral, rhetorical, or interpretive regularities across turns; and \textbf{Subtext} for unstated meaning beneath surface responses. Recall averages item-level credit for supported answers and correct rejections, while the other metrics normalize credited answer-key points. All four range from 0 to 1, and credit requires valid turn-level transcript evidence.

\paragraph{Process.} \emph{Strain} is the simulated interviewee's private 1--5 discomfort rating after each interviewer turn; its transcript mean is an auxiliary descriptor of conversational pressure and style.

Fixing these components standardizes downstream model identity but does not eliminate sensitivity to transcript style or rubric wording. A 75-item audit found automatic-score correlations of 0.985 and 0.946 with two human raters (human--human $r{=}0.930$); we therefore interpret the results as diagnostics under this fixed pipeline. Full agreement and error statistics are provided in the supplementary material.

\section{Human Interviewer-Turn Corpus}
\label{sec:training}

\paragraph{Data collection.} We assemble a quality-filtered corpus of human interviewer turns from the non-therapeutic interview forms represented in \bench{}. To reduce case-specific leakage, we exclude not only every benchmark case's source interview but also training interviews involving the same interviewee, the same case-specific event or focal narrative, or highly similar content. Because high-quality therapeutic interview data are scarce and often privacy-sensitive, we reserve this form for benchmark construction, making the therapeutic subset a held-out test of whether models can transfer from the other interview forms. No AnnoMI source interviews used in \bench{} or other therapeutic data are included in SFT.

\paragraph{Quality filtering.} We first normalize speaker turns in the interview transcripts and remove formatting errors. We then use GPT-5.5 with a predefined prompt to score interviewer utterances for topical relevance, conversational continuity, follow-up depth, and sensitivity to the interviewee's state. For interviews from different sources, we set source-specific quality thresholds to accommodate different types of content and balance the number of samples across sources. After threshold filtering and the removal of malformed and near-duplicate examples, the resulting corpus contains more than 73,000 training examples.

\paragraph{Corpus utility experiment.} We train two \dlmodel{} variants with standard full-parameter SFT: \textbf{\dlmodel{}-8B} from Qwen3-8B-Base and \textbf{\dlmodel{}-4B} from Qwen3-4B-Instruct-2507. Each trained model is compared with its own starting checkpoint, assessing corpus utility under base and instruction-tuned initialization settings. Implementation details and hyperparameters are provided in the supplementary material.


\section{Experiments}

\subsection{Setup}
\label{sec:setup}

\paragraph{Methods under evaluation.}
We evaluate four families of interviewers on the same 100-case \bench{} set, balanced at 20 cases per interview form: (1) closed-source models, GPT-5.5 and Claude Sonnet 4; (2) adapted agentic baselines, MimiTalk \citep{yu2025mimitalk}, SparkMe \citep{sparkme2026}, and StorySage \citep{talaei2025storysage}, all instantiated with GPT-5.5 as the underlying model; (3) Qwen3-8B-Base and Qwen3-4B-Instruct-2507 without our SFT; and (4) \dlmodel{}-8B and \dlmodel{}-4B. Because no official implementation of MimiTalk is publicly available, we reimplemented its interviewer scaffold from the published description and will release our implementation upon publication. The agentic baselines retain their published planning, supervision, memory, or multi-agent structures while being adapted to our benchmark interface.

\paragraph{Protocol and scoring.}
For each case, all methods receive the same public brief, interviewer-turn budget, and case-specific simulated-interviewee configuration. Agentic methods may use private intermediate states derived only from the brief and dialogue history; the shared budget applies to interviewer turns, while internal model calls follow the corresponding scaffold. For the primary evaluation, we run each method on all 100 cases and score the resulting transcripts with the fixed answerer--judge pipeline defined in Sec.~\ref{sec:metrics}. Full metric definitions, model snapshots, primary generation settings, and sensitivity-analysis protocols are provided in the supplementary material.

\paragraph{Fairness controls.}
No tested interviewer, including agentic systems, may access private case materials, including the Character Profile, disclosure rules, evolution triggers, answer keys, or scoring prompts. Web access and external retrieval are disabled, and all source interviews used to construct benchmark cases are excluded from the corpus used to fine-tune \dlmodel{}. All transcripts are evaluated by the same fixed answerer and scorers.

\paragraph{Human interviewer reference.}
To provide a human reference for calibration, ten participants interested in interviewing received a brief protocol orientation and each conducted two new interviews with the benchmark's simulated interviewees. They used the same public brief, interface, interviewer-turn budget, and downstream scoring pipeline as the model-based methods, without access to private case materials. After basic quality screening, the final human reference comprises 20 interviews, four per interview form.

\subsection{Main Results}
\label{sec:findings}

\paragraph{Overall comparison.}
Table~\ref{tab:main_results} reports the main evaluation snapshot across closed-source, agentic, open-source, and fine-tuned interviewer methods. We keep the core task dimensions separate: T1 Recall, T2 Contradiction, T3 Pattern, and T4 Subtext, alongside Memory-Fact elicitation and Strain. We also report two compact aggregates: Deep averages T2--T4, while Overall averages T1--T4 over each case's available dimensions; in the informational domain, where T3--T4 are omitted, Deep equals T2 and Overall averages T1--T2.

\begin{table*}[t]
\centering
\scriptsize
\begin{tabular*}{\textwidth}{@{\extracolsep{\fill}}lrrrrrrrrrr@{}}
\toprule
Method & Recall & Contr. & Pattern & Subtext & MF-Free & MF-Cond. & MF-Resist & Strain & Deep & Overall \\
\midrule

\multicolumn{11}{l}{\textit{Human reference}} \\
Human Ref.  & 0.9343 & 0.6842 & 0.6688 & 0.5717 & 0.8964 & 0.7231 & 0.5762 & 2.0522 & 0.6339 & 0.7268 \\
\midrule
\multicolumn{11}{l}{\textit{Closed-source models}} \\
GPT-5.5 & 0.6405 & \underline{0.2467} & 0.2701 & 0.1753 & 0.5934 & \textbf{0.3952} & 0.2988 & 1.8100 & 0.2454 & 0.3647 \\
Claude Sonnet 4 & 0.6256 & 0.2378 & \underline{0.2995} & \underline{0.2110} & \underline{0.6047} & \underline{0.3946} & \underline{0.3117} & 1.7978 & \underline{0.2621} & \underline{0.3721} \\
\midrule
\multicolumn{11}{l}{\textit{Agentic methods}} \\
MimiTalk & \underline{0.6727} & 0.2312 & 0.2725 & 0.1538 & 0.5747 & 0.3473 & 0.2375 & 1.3835 & 0.2499 & 0.3672 \\
SparkMe & 0.6572 & 0.1361 & 0.1541 & 0.0772 & 0.2739 & 0.1174 & 0.0492 & 1.2699 & 0.1479 & 0.2914 \\
StorySage & 0.5812 & 0.1684 & 0.1792 & 0.1094 & 0.4093 & 0.2421 & 0.1340 & 1.3318 & 0.1717 & 0.2901 \\
\midrule
\multicolumn{11}{l}{\textit{Open-source base models}} \\
Qwen3-8B-Base & 0.5642 & 0.1657 & 0.2090 & 0.1431 & 0.4172 & 0.1823 & 0.1396 & 1.9717 & 0.1761 & 0.2905 \\
Qwen3-4B-Instruct & 0.5618 & 0.1811 & 0.2375 & 0.1450 & 0.4200 & 0.2667 & 0.1769 & 1.9625 & 0.1951 & 0.3055 \\
\midrule
\multicolumn{11}{l}{\textit{Fine-tuned interviewers}} \\
\dlmodel{}-8B & \textbf{0.6741} & \textbf{0.2779} & \textbf{0.3379} & \textbf{0.2407} & \textbf{0.6765} & 0.3869 & \textbf{0.3371} & 1.6661 & \textbf{0.3039} & \textbf{0.4121} \\
\dlmodel{}-4B & 0.6197 & 0.1922 & 0.2710 & 0.1659 & 0.5665 & 0.3230 & 0.2187 & 1.6772 & 0.2267 & 0.3414 \\

\bottomrule
\end{tabular*}
\caption{Main results on \bench{}. Deep averages the available Contradiction, Pattern, and Subtext dimensions within each case before macro-averaging; informational Deep therefore equals Contradiction. Strain is an auxiliary style descriptor rather than a higher-is-better metric. Human Ref. contains 20 interviews and is reported for calibration only.}

\label{tab:main_results}
\end{table*}

\begin{table*}[t]
\centering
\scriptsize
\begin{tabular*}{\textwidth}{@{\extracolsep{\fill}}lrrrrrrrrrr@{}}
\toprule
& \multicolumn{2}{c}{Account.} & \multicolumn{2}{c}{Exper.} & \multicolumn{2}{c}{Therap.} & \multicolumn{2}{c}{Delib.} & \multicolumn{2}{c}{Info.} \\
\cmidrule(lr){2-3}\cmidrule(lr){4-5}\cmidrule(lr){6-7}\cmidrule(lr){8-9}\cmidrule(l){10-11}
System & Deep & Overall & Deep & Overall & Deep & Overall & Deep & Overall & Deep & Overall \\
\midrule
GPT-5.5 & \underline{0.2382} & 0.2903 & 0.1881 & 0.2967 & \underline{0.2394} & 0.3638 & 0.2282 & \underline{0.3345} & 0.3333 & 0.5381 \\
Claude Sonnet 4 & \textbf{0.2517} & \textbf{0.3143} & \underline{0.2311} & \underline{0.3252} & 0.2347 & 0.3561 & \underline{0.2428} & 0.3232 & 0.3500 & 0.5419 \\
MimiTalk & 0.1741 & 0.3043 & 0.1916 & 0.2928 & 0.2243 & \underline{0.3735} & 0.2158 & 0.3056 & \textbf{0.4438} & \underline{0.5599} \\
SparkMe & 0.0449 & 0.2014 & 0.1002 & 0.2338 & 0.1428 & 0.2972 & 0.1453 & 0.2566 & 0.3062 & 0.4679 \\
StorySage & 0.1493 & 0.2585 & 0.0850 & 0.2006 & 0.1685 & 0.3035 & 0.1661 & 0.2379 & 0.2896 & 0.4501 \\
Qwen3-8B-Base & 0.1797 & 0.2461 & 0.1416 & 0.2444 & 0.2021 & 0.3211 & 0.1549 & 0.2552 & 0.2021 & 0.3859 \\
Qwen3-4B-Instruct & 0.1497 & 0.2236 & 0.2102 & 0.2948 & 0.2099 & 0.3201 & 0.1600 & 0.2454 & 0.2458 & 0.4438 \\
\dlmodel{}-8B & 0.2325 & \underline{0.3093} & \textbf{0.3277} & \textbf{0.4110} & \textbf{0.2553} & \textbf{0.3823} & \textbf{0.2769} & \textbf{0.3743} & \underline{0.4271} & \textbf{0.5836} \\
\dlmodel{}-4B & 0.1531 & 0.2346 & 0.2156 & 0.3235 & 0.2094 & 0.3378 & 0.2094 & 0.3008 & 0.3458 & 0.5104 \\
\bottomrule
\end{tabular*}
\caption{Domain-level results. Informational cases omit Pattern and Subtext, so Deep equals Contradiction and Overall averages Recall and Contradiction.}

\label{tab:domain_results}
\end{table*}

\paragraph{Human reference and validation.}
The controlled human reference reaches Deep 0.6339 and Overall 0.7268, leaving a substantial calibration gap to every tested model. We further conduct three human validation studies. First, two reviewers independently audited a stratified 15-case construction sample and accepted all 15 cases and all 30 question--answer pairs. All 45 facts were directly verifiable from source evidence; agreement was 41/45 for fact-tier labels (quadratic-weighted $\kappa{=}0.928$) and 44/45 for fact-level disclosure decisions ($\kappa{=}0.956$). Second, two raters, blind to automated scores, rescored 75 items, with 15 each from MF, Recall, Contradiction, Pattern, and Subtext. Human--human exact agreement was 0.840 ($r{=}0.930$), while automated scores correlated at $r{=}0.985$ and $0.946$ with the two raters (MAE 0.020 and 0.030). Third, five reviewers each judged 50 randomized matched pairs of human and simulated-interviewee excerpts from the same cases. Each excerpt contained four exchanges; interviewer turns were rewritten as brief, content-equivalent questions, while respondent turns received symmetric mechanical cleanup. Mean human-identification accuracy was 51.2\% (128/250 judgments; reviewer range 44\%--62\%), and no reviewer performed significantly above chance in a two-sided exact binomial test; inter-rater agreement was also near chance (Fleiss' $\kappa{=}0.007$). Under these controls, reviewers could not reliably distinguish human from simulated respondents, supporting their use as a controlled evaluation substrate. Full protocols and statistics are provided in the supplementary material.

\paragraph{Public-source knowledge control.}
To test whether identifiable public sources could be recovered from model parameters, we selected ten cases whose public briefs contained strong source-identifying cues, such as named interviewees paired with distinctive programs, institutions, works, public offices, or event topics. Using only these briefs, and without an interview or external retrieval, we asked six interviewer models questions covering 59 hidden T1 facts. Only three of 354 model--fact evaluations were scored as recovered (0.8\%), and four of the six models recovered no hidden facts. The few matches concerned broadly available domain knowledge rather than source-specific personal details.

\paragraph{Utility of the interviewer-turn corpus.}
Standard full-parameter SFT on the 73K+ interviewer-turn corpus improves both model sizes across every reported evidence metric. Relative to Qwen3-8B-Base, \dlmodel{}-8B raises Deep from 0.1761 to 0.3039 and Overall from 0.2905 to 0.4121. At 4B, Deep increases from 0.1951 to 0.2267 and Overall from 0.3055 to 0.3414. These consistent gains support the utility of the corpus for adapting compact interviewers under \bench{}.

\paragraph{Sensitivity analyses.}
Across balanced 25-case component checks, replacing the answerer, scorer, or interviewee preserves the broad ordering: \dlmodel{}-8B leads Qwen3-8B-Base and matches or exceeds GPT-5.5. A separate three-trajectory analysis yields the same ordering. Full paired differences and intervals are reported in the supplementary material.

\paragraph{Comparison with closed-source baselines.}
\dlmodel{}-8B achieves the highest Deep and Overall scores among the evaluated model methods, at 0.3039 and 0.4121. It also outperforms GPT-5.5 and Claude Sonnet 4 on Recall, Contradiction, Pattern, and Subtext, indicating that its transcripts better support both factual recovery and interpretive analysis.

\paragraph{Agentic methods.}
With GPT-5.5 as the shared underlying model, agentic scaffolding changes the evidence profile but does not produce uniform gains. MimiTalk is the strongest agentic baseline, slightly exceeding direct GPT-5.5 in aggregate Deep and Overall and leading informational Deep. This Deep advantage is driven by the informational form, where Deep equals Contradiction; averaged over the four forms containing all three deep dimensions, direct GPT-5.5 remains stronger (0.2235 vs. 0.2015). All three agentic methods recover fewer conditional and resistant Memory-Facts than direct GPT-5.5, while SparkMe and StorySage also trail it on the aggregate evidence scores. Additional planning, memory, or multi-agent structure therefore does not by itself ensure better elicitation of guarded or interpretive evidence.

\paragraph{Domain-level behavior.}
Table~\ref{tab:domain_results} shows that the gains are not concentrated in a single interview form. \dlmodel{}-8B improves over Qwen3-8B-Base in Overall across all five forms, leading Overall in four forms and Deep in three. Although the training corpus contains no therapeutic interviews, it achieves the highest therapeutic Deep and Overall scores, at 0.2553 and 0.3823, showing transfer to an unseen interview form under \bench{}. Claude Sonnet 4 leads both aggregates in accountability interviews, while MimiTalk leads informational Deep.

\section{Qualitative Case Study}
\label{sec:case-study}

A simulated Deliberative case makes the aggregate difference concrete. Under the same persona and turn budget, GPT-5.5 and Qwen3-4B-Instruct sustain coherent discussions, but their trajectories end in public critique or interviewer-supplied interpretation. \dlmodel{}-8B instead moves from an open question about the interviewee's own habits to a self-observed pattern, a concrete regret, and its personal meaning.

\setlength{\tabcolsep}{4pt}
\renewcommand{\arraystretch}{1.18}
\begin{center}
\begin{tabularx}{\columnwidth}
  {@{}M{0.28\columnwidth}Y@{}}
\toprule
\textbf{System \& move} & \textbf{Abridged exchange} \\
\midrule
\makecell[tl]{GPT-5.5\\\emph{Critical}\\\emph{reflection}}
&
\textbf{Interviewer:} ``What did the public conversation about grit get wrong, and what did your own framing perhaps make too easy to get wrong?''
\textbf{Interviewee:} ``It treated grit as a kind of moral magic bullet \ldots{} I'm pretty achievement-oriented, so maybe that didn't help.'' \\
\addlinespace[0.45em]
\makecell[tl]{Qwen3-4B- \\ Instruct\\\emph{Supplied frame}}
&
\textbf{Interviewer:} ``Does that call for a redefinition of grit \ldots{} as responsible engagement?''
\textbf{Interviewee:} ``Your phrase responsible engagement resonates with me.'' \\
\addlinespace[0.45em]
\makecell[tl]{\dlmodel{}-8B\\\emph{Personal}\\\emph{evidence}}
&
\textbf{Interviewer:} ``What have you learned about your own character and habits and discipline?''
\textbf{Interviewee:} ``Discipline and follow-through are not the same as wisdom.''
A direct follow-up asks what still surprises or shames her; she recounts missing a close friend's funeral.
After a brief interviewer self-disclosure about rationalization, she adds:
``Rationalization \ldots{} doesn't feel like lying to yourself---it feels like thinking. \ldots{} It felt smaller than I wanted myself to be.'' \\
\bottomrule
\end{tabularx}
\end{center}

The distinction is not surface fluency but who contributes the new evidence and interpretation. GPT-5.5 elicits substantive criticism of grit as a public construct; Qwen3-4B-Instruct proposes ``responsible engagement,'' which the interviewee endorses. \dlmodel{}-8B leaves the initial interpretation open: the interviewee first distinguishes discipline from wisdom, then discloses a specific regret, and finally explains how rationalization made the decision feel reasonable. The funeral is a scored resistant Memory-Fact and was elicited only by \dlmodel{}-8B among ten system transcripts for this case. The example thus makes concrete how a stronger interview creates evidence for later personal interpretation rather than merely sounding thoughtful. The supplementary material provides the extended trajectories and additional cases.


\section{Conclusion}
We introduce \bench{}, which evaluates whether evidence produced through dynamic interactions supports factual recovery and deeper interpretation across five real-interview-grounded forms. Models remain well below the controlled human reference, and agentic frameworks do not consistently improve guarded-information elicitation. We also curate over 73,000 quality-filtered human interviewer turns. Standard SFT on this corpus lifts both compact models above their starting checkpoints on every evidence metric; \dlmodel{}-8B achieves the highest Deep and Overall scores among evaluated model methods and leads on the held-out therapeutic form.

\clearpage
\bibliography{references}

@article{tu2024amie,
  title={Towards conversational diagnostic artificial intelligence},
  author={Tu, Tao and Schaekermann, Mike and Palepu, Anil and Saab, Khaled and Freyberg, Jan and Tanno, Ryutaro and Wang, Amy and Li, Brenna and Amin, Mohamed and Cheng, Yong and others},
  journal={Nature},
  volume={642},
  number={8067},
  pages={442--450},
  year={2025},
  publisher={Nature Publishing Group UK London}
}

@inproceedings{huang2025magi,
  title={MAGI: multi-agent guided interview for psychiatric assessment},
  author={Bi, Guanqun and Chen, Zhuang and Liu, Zhoufu and Wang, Hongkai and Xiao, Xiyao and Xie, Yuqiang and Zhang, Wen and Huang, Yongkang and Chen, Yuxuan and Peng, Libiao and others},
  booktitle={Findings of the Association for Computational Linguistics: ACL 2025},
  pages={24898--24921},
  year={2025}
}

@article{yu2025mimitalk,
  title={MimiTalk: Revolutionizing Qualitative Research with Dual-Agent AI},
  author={Liu, Fengming and Yu, Shubin},
  journal={arXiv preprint arXiv:2511.03731},
  year={2025}
}

@article{sparkme2026,
  title={Sparkme: Adaptive semi-structured interviewing for qualitative insight discovery},
  author={Anugraha, David and Padmakumar, Vishakh and Yang, Diyi},
  journal={arXiv preprint arXiv:2602.21136},
  year={2026}
}

@inproceedings{talaei2025storysage,
  title={StorySage: Conversational Autobiography Writing Powered by a Multi-Agent Framework},
  author={Talaei, Shayan and Li, Meijin and Grover, Kanu and Hippler, James Kent and Yang, Diyi and Saberi, Amin},
  booktitle={Proceedings of the 38th Annual ACM Symposium on User Interface Software and Technology},
  pages={1--26},
  year={2025}
}

@inproceedings{wuttke2024aiconv,
  title={AI conversational interviewing: Transforming surveys with LLMs as adaptive interviewers},
  author={Wuttke, Alexander and A{\ss}enmacher, Matthias and Klamm, Christopher and Lang, Max M and W{\"u}rschinger, Quirin and Kreuter, Frauke},
  booktitle={Proceedings of the 9th Joint SIGHUM Workshop on Computational Linguistics for Cultural Heritage, Social Sciences, Humanities and Literature (LaTeCH-CLfL 2025)},
  pages={179--204},
  year={2025}
}

@inproceedings{spangher2025newsinterview,
  title={NewsInterview: a dataset and a playground to evaluate LLMs’ grounding gap via informational interviews},
  author={Spangher, Alexander and Lu, Michael and Kalyan, Sriya and Cho, Hyundong Justin and Huang, Tenghao and Shi, Weiyan and May, Jonathan},
  booktitle={Proceedings of the 63rd Annual Meeting of the Association for Computational Linguistics (Volume 1: Long Papers)},
  pages={32895--32925},
  year={2025}
}

@book{rogers1957active,
  title={Active listening},
  author={Rogers, Carl Ransom and Farson, Richard Evans},
  year={2021},
  publisher={Mockingbird Press}
}

@book{miller2013motivational,
  title={Motivational interviewing: Helping people change},
  author={Miller, William R and Rollnick, Stephen},
  year={2012},
  publisher={Guilford press}
}

@article{romano2016understanding,
  title={Understanding the process of motivational interviewing: A review of the relational and technical hypotheses},
  author={Romano, Mia and Peters, Lorna},
  journal={Psychotherapy Research},
  volume={26},
  number={2},
  pages={220--240},
  year={2016},
  publisher={Taylor \& Francis}
}

@incollection{portelli1991death,
  title={What makes oral history different},
  author={Portelli, Alessandro},
  booktitle={The oral history reader},
  pages={77--88},
  year={2002},
  publisher={Routledge}
}

@article{mediq2024,
  title={Mediq: Question-asking llms and a benchmark for reliable interactive clinical reasoning},
  author={Li, Shuyue S and Balachandran, Vidhisha and Feng, Shangbin and Ilgen, Jonathan S and Pierson, Emma and Koh, Pang W and Tsvetkov, Yulia},
  journal={Advances in Neural Information Processing Systems},
  volume={37},
  pages={28858--28888},
  year={2024}
}

@article{reqelicitgym2026,
  title={ReqElicitGym: An Evaluation Environment for Interview Competence in Conversational Requirements Elicitation},
  author={Jin, Dongming and Jin, Zhi and Fang, Zheng and Li, Linyu and Yang, XiaoTian and He, Yuanpeng and Chen, Xiaohong},
  journal={arXiv preprint arXiv:2602.18306},
  year={2026}
}

@inproceedings{proactiveeval2025,
  title={Proactiveeval: A unified evaluation framework for proactive dialogue agents},
  author={Liu, Tianjian and Wan, Fanqi and Guo, Jiajian and Quan, Xiaojun},
  booktitle={Proceedings of the 64th Annual Meeting of the Association for Computational Linguistics (Volume 1: Long Papers)},
  pages={41068--41100},
  year={2026}
}

@article{montgomery2008broadcast,
  title={The discourse of the broadcast news interview: A typology},
  author={Montgomery, Martin},
  journal={Journalism studies},
  volume={9},
  number={2},
  pages={260--277},
  year={2008},
  publisher={Taylor \& Francis}
}

@article{berner2020doxastic,
  title={From doxastic to epistemic: A typology and critique of qualitative interview styles},
  author={Berner-Rodoreda, Astrid and B{\"a}rnighausen, Till and Kennedy, Caitlin and Brinkmann, Svend and Sarker, Malabika and Wikler, Daniel and Eyal, Nir and McMahon, Shannon A},
  journal={Qualitative inquiry},
  volume={26},
  number={3-4},
  pages={291--305},
  year={2020},
  publisher={Sage Publications Sage CA: Los Angeles, CA}
}

@inproceedings{kim2023fantom,
  title={FANToM: A benchmark for stress-testing machine theory of mind in interactions},
  author={Kim, Hyunwoo and Sclar, Melanie and Zhou, Xuhui and Bras, Ronan and Kim, Gunhee and Choi, Yejin and Sap, Maarten},
  booktitle={Proceedings of the 2023 Conference on Empirical Methods in Natural Language Processing},
  pages={14397--14413},
  year={2023}
}

@inproceedings{chen2024tombench,
  title={ToMBench: Benchmarking theory of mind in large language models},
  author={Chen, Zhuang and Wu, Jincenzi and Zhou, Jinfeng and Wen, Bosi and Bi, Guanqun and Jiang, Gongyao and Cao, Yaru and Hu, Mengting and Lai, Yunghwei and Xiong, Zexuan and others},
  booktitle={Proceedings of the 62nd Annual Meeting of the Association for Computational Linguistics (Volume 1: Long Papers)},
  pages={15959--15983},
  year={2024}
}

@inproceedings{sravanthi2024pub,
  title={Pub: A pragmatics understanding benchmark for assessing llms’ pragmatics capabilities},
  author={Sravanthi, Settaluri and Doshi, Meet and Tankala, Pavan and Murthy, Rudra and Dabre, Raj and Bhattacharyya, Pushpak},
  booktitle={Findings of the Association for Computational Linguistics: ACL 2024},
  pages={12075--12097},
  year={2024}
}

@inproceedings{nie2021decode,
  title={I like fish, especially dolphins: Addressing contradictions in dialogue modeling},
  author={Nie, Yixin and Williamson, Mary and Bansal, Mohit and Kiela, Douwe and Weston, Jason},
  booktitle={Proceedings of the 59th Annual Meeting of the Association for Computational Linguistics and the 11th International Joint Conference on Natural Language Processing (Volume 1: Long Papers)},
  pages={1699--1713},
  year={2021}
}

@article{personality2025interview,
  title={Evaluating LLM alignment on personality inference from real-world interview data},
  author={Zhu, Jianfeng and Maharjan, Julina and Li, Xinyu and Coifman, Karin G and Jin, Ruoming},
  journal={arXiv preprint arXiv:2509.13244},
  year={2025}
}

@inproceedings{zhang2024clamber,
  title={CLAMBER: A benchmark of identifying and clarifying ambiguous information needs in large language models},
  author={Zhang, Tong and Qin, Peixin and Deng, Yang and Huang, Chen and Lei, Wenqiang and Liu, Junhong and Jin, Dingnan and Liang, Hongru and Chua, Tat-Seng},
  booktitle={Proceedings of the 62nd Annual Meeting of the Association for Computational Linguistics (Volume 1: Long Papers)},
  pages={10746--10766},
  year={2024}
}

@article{aiinterviewer2026,
  title={The {AI} interviewer: multi-faceted evaluation of adaptive questioning by large language models},
  author={Panfilova, Anastasia and Bolshev, Vadim and Mozikov, Mikhail and Latynov, Vladislav and Vanin, Alexander and Nestik, Timofei and Nourkova, Veronika and Vlasova, Arina and Kozin, Mikhail and Serohvostov, Aleksandr and Tarasova, Elizaveta and Nikolenko, Sergey},
  journal={Scientific Reports},
  volume={16},
  number={1},
  pages={20257},
  year={2026},
  doi={10.1038/s41598-026-46517-7}
}

@book{kvale2015interviews,
  title={InterViews: Learning the Craft of Qualitative Research Interviewing},
  author={Kvale, Steinar and Brinkmann, Svend},
  edition={2},
  year={2009},
  publisher={SAGE Publications}
}

@inproceedings{zhou2024sotopia,
  title={{SOTOPIA}: Interactive Evaluation for Social Intelligence in Language Agents},
  author={Zhou, Xuhui and Zhu, Hao and Mathur, Leena and Zhang, Ruohong and Yu, Haofei and Qi, Zhengyang and Morency, Louis-Philippe and Bisk, Yonatan and Fried, Daniel and Neubig, Graham and Sap, Maarten},
  booktitle={International Conference on Learning Representations},
  year={2024},
  url={https://openreview.net/forum?id=mM7VurbA4r}
}

@article{yao2024taubench,
  title={{$\tau$-bench}: A Benchmark for Tool-Agent-User Interaction in Real-World Domains},
  author={Yao, Shunyu and Shinn, Noah and Razavi, Pedram and Narasimhan, Karthik},
  journal={arXiv preprint arXiv:2406.12045},
  year={2024}
}

@inproceedings{liu2024agentbench,
  title={{AgentBench}: Evaluating {LLMs} as Agents},
  author={Liu, Xiao and Yu, Hao and Zhang, Hanchen and Xu, Yifan and Lei, Xuanyu and Lai, Hanyu and Gu, Yu and Ding, Hangliang and Men, Kaiwen and Yang, Kejuan and Zhang, Shudan and Deng, Xiang and Zeng, Aohan and Du, Zhengxiao and Zhang, Chenhui and Shen, Sheng and Zhang, Tianjun and Su, Yu and Sun, Huan and Huang, Minlie and Dong, Yuxiao and Tang, Jie},
  booktitle={International Conference on Learning Representations},
  year={2024},
  url={https://openreview.net/forum?id=zAdUB0aCTQ}
}

@article{clarq2024,
  title={{ClarQ-LLM}: A Benchmark for Models Clarifying and Requesting Information in Task-Oriented Dialog},
  author={Gan, Yujian and Li, Changling and Xie, Jinxia and Wen, Luou and Purver, Matthew and Poesio, Massimo},
  journal={arXiv preprint arXiv:2409.06097},
  year={2024}
}
\appendix

\end{document}